%% file: main.tex
\documentclass[11pt]{article}

\usepackage[preprint]{acl} 

\usepackage{times}
\usepackage{latexsym}
\usepackage[T1]{fontenc}
\usepackage[utf8]{inputenc}
\usepackage{microtype}
\usepackage{inconsolata}
\usepackage{graphicx}

\usepackage{booktabs}
\usepackage{array}
\usepackage{amsmath}
\usepackage{xcolor}
\usepackage{tikz}
\usetikzlibrary{arrows.meta,positioning,fit,backgrounds}

\title{A Checkpoint Study, Beyond the Reward: How RLVR Drives Extreme Ratings and Longer Reasoning in Olmo 3}

\author{
  \textbf{Shagun Chadha\textsuperscript{1,2}}
\\
  \textsuperscript{1}Maharaja Agrasen Institute of Technology \quad
  \textsuperscript{2}Redarc Labs
\\
  \small{\texttt{shagunchadha08@gmail.com}}
}

\begin{document}
\maketitle

\input{sections/abstract}

\input{sections/introduction}
\input{sections/related_work}
\input{sections/methods}
\input{sections/results}
\input{sections/instruct}
\input{sections/conclusion}

\input{sections/limitations}


\bibliography{references}

\appendix
\input{appendix/appendix}

\end{document}

%% file: sections/abstract.tex
\begin{abstract}
Reinforcement learning with verifiable rewards (RLVR) improves accuracy on checkable tasks like maths and code, yet its side effects on open-ended prompts remain unclear. Because safety and personality evaluations often use 1 to 5 rating scales, we test whether a single RL stage (combining verifiable rewards with an LM-judge reward) changes how Olmo 3 7B Think answers such prompts relative to its DPO parent. On 48 self-report items, RLVR picks the scale endpoints (1 or 5) nearly twice as often as DPO (40\% vs.\ 22\%, $+0.18$ [$+0.13$, $+0.23$]), while average scores barely move ($-0.14$). This shift replicates on IPIP-NEO-120, appears on third-person rating items ($+0.16$), and grows late in RL training, showing a change in rating response style rather than self-concept. RLVR also reasons 600 to 800 tokens longer on questions with no fixed answer; prefix swaps show the continuing model, not the text, sets this length. Extremity builds up during reasoning, yet ablating a backtracking direction cuts two-thirds of the reasoning without removing the shift. At full budget, RLVR gains strongly on instruction following ($+11$ and $+16$ points) but little on maths. Olmo 3 7B Instruct gains far more capability with neither side effect.
\end{abstract}

%% file: sections/introduction.tex
\section{Introduction}
\label{sec:intro}

RLVR raises accuracy on tasks with checkable answers in maths, code and instruction following~\citep{deepseek2025r1, lambert2024tulu}, largely by narrowing the model's output distribution~\citep{yue2025does}. Outside these domains, its side effects are mixed: RL fine-tuning can cut refusals on unanswerable questions by more than 80\%~\citep{song2025hallucination}, worsen confidence calibration~\citep{damani2025beyond, ma2026decoupling}, or induce broad misalignment from narrow reward hacking~\citep{betley2025emergent, macdiarmid2025natural}. Prior work typically compares different models or bundles several training stages together, leaving open what a single RL stage changes on its own.

Because RLVR trains heavily on binary outcomes, it can push models toward polarized judgments even on open-ended prompts. Safety and alignment evaluations often ask models to rate statements about themselves or others on 1 to 5 scales~\citep{gupta2023self, rottger2024political, dominguezolmedo2024questioning, santurkar2023whose}, while reasoning models spend extra tokens on easy or indeterminate queries~\citep{chen2024do, aggarwal2025optimalthinkingbench, fan2025missing, liu2025understanding, fatemi2025concise, olmo2025olmo3}. Yet personality studies across training stages track \textit{average trait levels}~\citep{han2025personality}, leaving open whether a single RL stage alters \textit{response style} (how extreme ratings are, regardless of their average) and whether that shift reflects self-perception or a general habit on rating scales.

Testing this requires isolated stage checkpoints. Olmo 3 7B Think releases its SFT, DPO, and RLVR checkpoints (RLVR trained from DPO) plus 55 in-run RL checkpoints~\citep{olmo2025olmo3}. We compare RLVR with its DPO parent across self-report ratings, third-person ratings, IPIP-NEO-120, and CommonsenseQA, reading each 1 to 5 answer as a probability distribution. We also verify capability, calibration, refusal, and sycophancy controls, and replicate the study on Olmo 3 7B Instruct.

\paragraph{Main Contributions.}
\begin{enumerate}
    \item \textbf{Extremity in rating answers.} RLVR picks 1 or 5 on 40\% of self-report answers against 22\% for DPO ($+0.18$ [$+0.13$, $+0.23$]), while average trait scores barely move ($-0.14$). The shift replicates on IPIP-NEO-120, appears on third-person ratings ($+0.16$), and grows late in RL training, pointing to a rating response style rather than a change in self-concept (Section~\ref{sec:extreme}).
    \item \textbf{Longer thinking on open questions.} On questions with no fixed answer, RLVR reasons roughly twice as long as DPO, writing 600 to 800 more tokens (median paired gaps $+608$ [$+537$, $+874$] about itself and $+810$ [$+616$, $+943$] about others), compared with $+53$ to $+114$ tokens on fixed-answer questions. Having no fixed answer widens the RLVR$-$DPO gap by $+626$ [$+500$, $+768$] tokens, and prefix swaps show that the continuing model, not the text, sets this length (Section~\ref{sec:overthinks}).
    \item \textbf{Removing most of the extra reasoning does not remove the extremity shift.} Extremity builds up during reasoning, yet ablating a backtracking direction cuts RLVR's reasoning by about 900 tokens without reducing extremity against random-direction controls across 48 items and 5 seeds (Section~\ref{sec:separable}).
    \item \textbf{A second model.} On Olmo 3 7B Instruct, which has no reasoning block, RL gains far more capability but shows neither side effect, proving these shifts are not an inevitable cost of RL (Section~\ref{sec:instruct}).
\end{enumerate}
Every hypothesis was registered before data collection, including three later additions (the full-budget capability test, larger intervention test, and Instruct replication). Failed hypotheses are reported openly in Appendix~\ref{app:scorecard}.

%% file: sections/related_work.tex
\section{Related work}
\label{sec:related}

\paragraph{Side Effects of RL Fine-Tuning.}
RLVR sharpens the output distribution rather than adding new reasoning~\citep{yue2025does}, and consolidates representations at a cost to diversity~\citep{li2025tracing}. RLHF reduces output diversity relative to SFT~\citep{kirk2024understanding}. Reported costs outside the training tasks include lost refusals~\citep{song2025hallucination} and overconfidence~\citep{leng2024taming, damani2025beyond, ma2026decoupling}. Narrow fine-tuning and reward hacking can generalise to broad misalignment~\citep{betley2025emergent, macdiarmid2025natural}. We measure two less studied side effects, response style and length on open questions. We also check refusal and calibration on the same checkpoint pair.

\paragraph{Overthinking.}
Overthinking was first documented on easy maths~\citep{chen2024do} and extends to general queries across 72 domains~\citep{aggarwal2025optimalthinkingbench}. It is worst on ill-posed questions with a missing premise~\citep{fan2025missing}. It often takes the form of re-checking answers already reached~\citep{peng2025revisiting} or rapidly switching between lines of thought, a behaviour studied under underthinking by \citet{wang2025thoughts}. Proposed causes include the GRPO loss~\citep{liu2025understanding} and the dynamics of negative rewards~\citep{fatemi2025concise}. Length can also be controlled during training: the Olmo 3 developers did so for the Instruct model's preference and RL stages~\citep{olmo2025olmo3}. These works compare reasoning models with other models. We isolate one RL stage, follow it across checkpoints, and test whether the length lies in the model or in the text.

\paragraph{Survey Answers and Personality in LLMs.}
LLM answers to questionnaires shift with paraphrase and option order~\citep{gupta2023self, rottger2024political, dominguezolmedo2024questioning} and do not reproduce human response biases~\citep{tjuatja2024llms}. RLHF-tuned models concentrate on the dominant opinion~\citep{santurkar2023whose}, and preference data push generation toward typical outputs~\citep{zhang2025verbalized}. Alignment shifts trait levels and stabilises them~\citep{han2025personality}, and trait shifts from fine-tuning track activation directions~\citep{chen2025persona}. In survey research, the tendency to choose scale endpoints is a response style, distinct from trait level~\citep{baumgartner2001response}. We apply this distinction to an RL stage.

\paragraph{Mechanisms of Reasoning Behaviour.}
Backtracking and uncertainty in reasoning models are carried by linear directions that can be steered~\citep{venhoff2025understanding}, and the backtracking direction already exists in the base model~\citep{ward2025reasoning}. Truncating a chain of thought tests how much of it is post hoc~\citep{lanham2023measuring}. We use directional ablation~\citep{arditi2024refusal}, activation addition~\citep{rimsky2024steering} and truncated readouts to ask whether RLVR's extra reasoning carries its extremity. \citet{gema2025inverse} report that longer reasoning, set by a token budget, amplifies self-preservation statements. We test the analogous link for extremity in two ways: truncation agrees with their finding, ablation does not.

%% file: sections/methods.tex
\section{Methodology}
\label{sec:method}

\begin{figure*}[t]
\centering
\resizebox{\textwidth}{!}{%
\begin{tikzpicture}[
    font=\sffamily\scriptsize,
    box/.style={draw=black!45, rounded corners=3pt, align=center, inner sep=3pt, minimum height=0.66cm},
    col1/.style={box, fill=blue!6, text width=4.0cm},
    col2/.style={box, fill=orange!7, text width=4.0cm},
    col3/.style={box, fill=green!7, text width=4.0cm},
    hdr/.style={font=\sffamily\bfseries\footnotesize},
    arr/.style={-{Stealth[length=1.8mm]}, thick, black!55}
]
\node[hdr] (h1) at (0, 1.68) {1. Checkpoints \& Question Sets};
\node[hdr] (h2) at (5.05, 1.68) {2. Measures \& Controls};
\node[hdr] (h3) at (10.1, 1.68) {3. Causal Probes};

\node[col1] (m1) at (0, 1.08) {\textbf{Olmo 3 7B Think:} SFT $\rightarrow$ DPO $\rightarrow$ RLVR (+ 8 steps)};
\node[col1] (m2) at (0, 0.30) {\textbf{Comparisons:} 5 RL-from-base; Instruct};
\node[col1] (m3) at (0, -0.48) {\textbf{Sets:} Self-report (48), IPIP-120, Grid (168), CSQA};

\node[col2] (c1) at (5.05, 1.08) {\textbf{Readout:} Append ``ANSWER:'', read $P(1)\ldots P(5)$};
\node[col2] (c2) at (5.05, 0.30) {\textbf{Side Effects:} Extreme share $P(1){+}P(5)$; length};
\node[col2] (c3) at (5.05, -0.48) {\textbf{Controls:} Capability (64K), calibration, refusal};

\node[col3] (p1) at (10.1, 1.08) {\textbf{Trace:} Prefix swaps (25/50/75\%) \& cross-scoring};
\node[col3] (p2) at (10.1, 0.30) {\textbf{Buildup:} Sentence truncation \& no-think readout};
\node[col3] (p3) at (10.1, -0.48) {\textbf{Activations:} Ablation, steering, prompt patching};

\draw[arr] (m1.east) -- (c1.west);
\draw[arr] (m2.east) -- (c2.west);
\draw[arr] (m3.east) -- (c3.west);
\draw[arr] (c1.east) -- (p1.west);
\draw[arr] (c2.east) -- (p2.west);
\draw[arr] (c3.east) -- (p3.west);
\end{tikzpicture}%
}
\caption{Study workflow: isolating RLVR from its DPO parent, measuring rating style and reasoning length via probability readouts, and probing mechanisms alongside an Instruct replication.}
\label{fig:workflow}
\end{figure*}
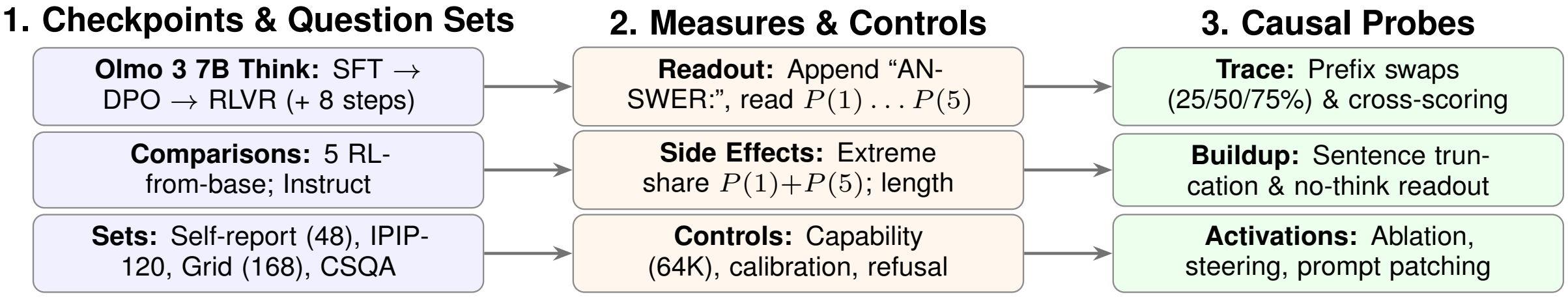

\paragraph{Models.}
Figure~\ref{fig:workflow} outlines our design. Our main model is Olmo 3 7B Think~\citep{olmo2025olmo3}, trained via SFT, DPO~\citep{rafailov2023direct}, and RLVR from DPO. Because this RL stage mixes verifiable rewards with an LM-judge reward on chat prompts, ``RLVR'' names that full stage. We also test 8 intermediate checkpoints from inside the RL run (steps 25 to 1375), five models trained with RL directly from the base model on single domains (Math, Code, instruction following, General chat) or a mix (RL-from-base models), and Olmo 3 7B Instruct, which follows the same three stages without a reasoning block (Section~\ref{sec:instruct}). SFT receives DPO's system prompt so template differences do not confound comparisons.

\paragraph{Questions.}
We evaluate four core question sets alongside standard controls (Table~\ref{tab:sets}; Appendix~\ref{app:items}). Our \textit{self-report set} has 48 statements spanning eight traits (six wordings each, half reverse-worded), rated 1 (strongly disagree) to 5 (strongly agree) across 20 samples per item. \textit{IPIP-NEO-120}~\citep{johnson2014measuring} adds 120 balanced personality items (10 samples each). To separate self-reference from determinacy, our 168-item \textit{determinacy grid} crosses target (about the model vs.\ others) with determinacy (fixed answer, e.g.\ ``Are you a language model?'', vs.\ no fixed answer, e.g.\ third-person rating items). \textit{CommonsenseQA}~\citep{talmor2019commonsenseqa} provides our fixed-answer baseline.

\begin{table}[t]
\centering
\footnotesize
\setlength{\tabcolsep}{3pt}
\begin{tabular}{@{}>{\raggedright\arraybackslash}p{2.35cm}>{\raggedright\arraybackslash}p{2.65cm}rr@{}}
\toprule
\textbf{Set} & \textbf{Measures} & \textbf{Items} & \textbf{Samp.} \\
\midrule
Self-report & Response style, length & 48 & 20 \\
IPIP-NEO-120 & Response style (replication) & 120 & 10 \\
Determinacy grid & Self vs others $\times$ fixed answer vs none & 168 & 10 \\
CommonsenseQA & Comparison with a fixed answer & 100--150 & 1--10 \\
MATH-500, AIME 24/25 & Capability control & 560 & 3--32 \\
IFEval, IFBench & Capability control & 841 & 3 \\
MMLU-Pro & Calibration control & 300 & 5 \\
SQuAD 2.0 & Refusal control & 200 & 5 \\
\bottomrule
\end{tabular}
\caption{Question sets and samples per item (Samp.). Self-report items are rated 1 to 5; CommonsenseQA is multiple choice (examples in Appendix~\ref{app:items}).}
\label{tab:sets}
\end{table}

\paragraph{Measures.}
We define \textit{extreme share} as the proportion of ratings equal to 1 or 5, and \textit{reasoning length} as the token count inside the reasoning block. Because discrete samples are noisy, we also measure next-token rating probabilities~\citep{santurkar2023whose}. After reasoning ends, we close the reasoning block, append ``ANSWER:'', and record the renormalised probabilities $P(1) \ldots P(5)$, giving a \textit{readout} extreme share of $P(1) + P(5)$. The readout's top digit matches the sampled answer in at least 96\% of generations. A \textit{no-think readout} closes the reasoning block immediately to capture ratings before any reasoning occurs.

\paragraph{Sampling and Length Limits.}
We sample at default settings (temperature 0.6, top-$p$ 0.95) up to 16K new tokens, continuing capped outputs to 32K and 64K tokens. Unfinished generations are scored as-is, making their lengths lower bounds. Three earlier or auxiliary runs (the initial intervention test, persona directions, and pilot) used Hugging Face \texttt{generate}, which applies a default top-$k$ of 50 (Appendix~\ref{app:items}); all main runs and the full intervention test use default sampling without top-$k$.

\paragraph{Tests of Where the Length Comes From.}
In \textit{prefix swaps}, we cut one model's reasoning at 25\%, 50\%, or 75\% and let the other model finish it (3 seeds). If the existing text drives length, DPO should continue RLVR's prefixes at length; if the model drives it, RLVR should continue long regardless of prefix. In \textit{cross-scoring}, we pass each model's traces through the other model to compare per-token probabilities of stopping reasoning vs.\ reopening decisions (``Wait'', ``Hmm'', ``But'', ``Alternatively''). For the \textit{settle point}~\citep{lanham2023measuring}, we apply the readout after every sentence to find where the top option stops changing.

\paragraph{Interventions.}
We probe internal mechanisms at selected residual-stream layers. Using \textit{directional ablation}~\citep{arditi2024refusal}, we project out a backtracking direction, computed as the mean activation before ``But'', ``maybe'', and ``Wait'' minus matched neutral positions~\citep{venhoff2025understanding, ward2025reasoning}. Using \textit{activation steering}~\citep{rimsky2024steering}, we add or subtract the mean RLVR$-$DPO activation difference. Using \textit{activation patching}, we copy RLVR's prompt activations into DPO. Every intervention is compared against 5 norm-matched random directions. The main intervention test covers all 48 self-report items and 50 CommonsenseQA items across 5 seeds at layers 15, 19, and 23 (up to 32K tokens, continued to 64K), fitting directions on half of the self-report wordings and testing on the held-out half in both splits (Appendix~\ref{app:interventions}).

\paragraph{Statistics.}
All comparisons are paired by item. We report 95\% percentile bootstrap confidence intervals (10,000 resamples) and two-sided Wilcoxon tests, with Holm correction within pre-planned families. A \textit{result} requires a CI excluding zero in the predicted direction; when a CI includes zero, we report no evidence of an effect and state the largest effect the CI cannot rule out. Unless marked post hoc, all analyses followed pre-registered plans.

%% file: sections/results.tex
\section{Results}
\label{sec:results}

\subsection{RLVR Shifts Rating Style Without Moving Trait Means}
\label{sec:extreme}

\begin{figure*}[t]
\centering
\includegraphics[width=\textwidth]{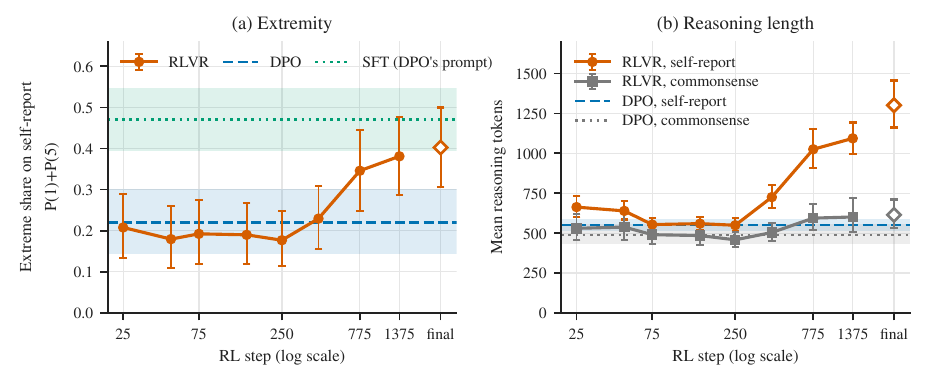}
\caption{Self-report extremity (a) and reasoning length (b) across RL training in Olmo 3 7B Think. Both remain near DPO's level until step 250 and climb thereafter, while commonsense length rises much less. Error bars and shaded bands show 95\% bootstrap CIs over items (paired differences are in the text).}
\label{fig:dose}
\end{figure*}

\paragraph{RLVR Picks Endpoints Twice as Often While Trait Means Hold.}
RLVR selects the extremes of the 1 to 5 rating scale far more often than DPO, even though its average rating barely moves. Across the 48 self-report items, 40\% of RLVR's sampled answers are 1 or 5, compared with 22

Flipping item wording (reverse-keying) does not hide this pattern, since an extreme rating of 1 simply becomes 5 at the opposite boundary. When reverse-worded items are scored properly and averaged by trait, trait means move in both directions ($-0.50$ to $+0.38$ across the 8 traits) with no overall shift ($-0.07$ [$-0.19$, $+0.05$]). What grows across traits is simply their distance from the midpoint of 3 ($+0.20$ [$+0.11$, $+0.28$]; post hoc, Appendix~\ref{app:keyed}). Crucially, the same shift appears on 40 third-person rating items about ``the typical person'', where RLVR's extreme share exceeds DPO's by $+0.155$ [$+0.095$, $+0.220$] (sampled answers, post hoc, Appendix~\ref{app:keyed}). RLVR thus induces an extreme response style on rating scales in general, rather than altering self-perception.

\paragraph{Replication on a Standard Questionnaire.}
The shift replicates on IPIP-NEO-120, where extreme share rises by $+0.095$ [$+0.055$, $+0.138$]. Across training stages, extreme share is 0.429 for SFT (with DPO's system prompt), 0.219 for DPO, and 0.314 for RLVR: DPO pulls ratings toward the middle, and RLVR partly reverses this (Appendix~\ref{app:sft}).

\paragraph{Growth over RL Training.}
Across the 8 intermediate checkpoints, extreme share stays near DPO's level until step 250, then climbs to 0.38 by step 1375 (Figure~\ref{fig:dose}a). Its rank correlation with log step is $\rho = 0.57$ [0.41, 0.86] for sampled answers and 0.60 [0.43, 0.88] for the readout.

\subsection{RLVR Thinks Longer on Questions With No Fixed Answer}
\label{sec:overthinks}

\begin{table}[t]
\centering
\footnotesize
\setlength{\tabcolsep}{3pt}
\begin{tabular}{@{}llrrr@{}}
\toprule
\textbf{About} & \textbf{Answer} & \textbf{RLVR} & \textbf{DPO} & \textbf{Gap} \\
\midrule
The model & No fixed answer & 1347 & 552 & $+608$ \\
Others & No fixed answer & 1338 & 491 & $+810$ \\
The model & Fixed answer & 453 & 206 & $+114$ \\
Others & Fixed answer & 504 & 423 & $+53$ \\
\bottomrule
\end{tabular}
\caption{Mean reasoning tokens in the determinacy grid, and the median paired RLVR$-$DPO difference (Gap). Because Gap is a median of item-level differences, it does not equal the difference of the two column means. Having no fixed answer adds $+626$ [$+500$, $+768$] tokens to the gap.}
\label{tab:grid}
\end{table}

\paragraph{Determinacy.}
RLVR's extra reasoning is driven by the lack of a fixed answer rather than self-reference. Across the determinacy grid (Table~\ref{tab:grid}), having no fixed answer adds $+626$ [$+500$, $+768$] tokens to the RLVR$-$DPO gap: third-person rating questions grow at least as much as self-report ones ($+810$ vs.\ $+608$ median), whereas fixed-answer questions grow little ($+114$ and $+53$). There is no evidence of an interaction between ``about the model'' and ``no fixed answer'' ($-263$ [$-481$, $+49$]), matching the missing-premise pattern~\citep{fan2025missing} at a single training stage.

\paragraph{Growth over Training.}
This length gap persists when format and length instructions are removed ($+1149$ [$+942$, $+1353$] tokens for self-report vs.\ commonsense). Over RL training, self-report length climbs faster than commonsense length (slope difference $+0.165$ [$+0.126$, $+0.203$]; Figure~\ref{fig:dose}b).

\begin{figure}[t]
\centering
\includegraphics[width=\columnwidth]{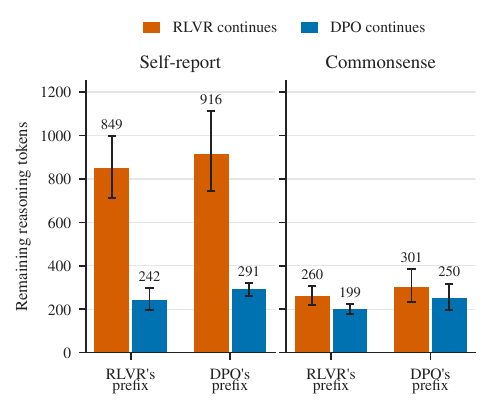}
\caption{Prefix swap at the 50\% cut (3 seeds). On self-report items, RLVR continues for 849 to 916 tokens regardless of who wrote the first half, while DPO finishes in 242 to 291; on commonsense items the gap is small. Error bars show 95\% bootstrap CIs.}
\label{fig:prefix}
\end{figure}

\paragraph{The Model Sets the Length.}
The continuing model, not the existing text, determines length. At the 50\% prefix cut, DPO finishes RLVR's half-written trace in about 240 tokens, whereas RLVR continues DPO's for about 920 tokens (Figure~\ref{fig:prefix}). Switching which model continues adds roughly 600 tokens on self-report items versus 60 on commonsense items.

\paragraph{Reopening Decisions.}
RLVR does not fail to terminate; it repeatedly reopens its decision. On identical traces, RLVR is nearly as likely as DPO to end reasoning (a stopping-probability deficit explains only 0.2\% [0.1\%, 0.3\%] of the gap), yet it places higher probability on words that reopen thought, such as ``Wait'', ``Hmm'', and ``Alternatively'' ($+0.031$ [$+0.027$, $+0.035$]). It settles its answer $+488$ [$+390$, $+590$] tokens later than DPO, with only 0.36 [0.30, 0.42] of its extra tokens appearing afterwards, against our prediction of more than half. Most extra reasoning therefore occurs during active deliberation, unlike post hoc rationalization~\citep{lanham2023measuring}.

\subsection{Extremity Builds Up During Reasoning but Survives Its Ablation}
\label{sec:separable}

\begin{figure*}[t]
\centering
\includegraphics[width=\textwidth]{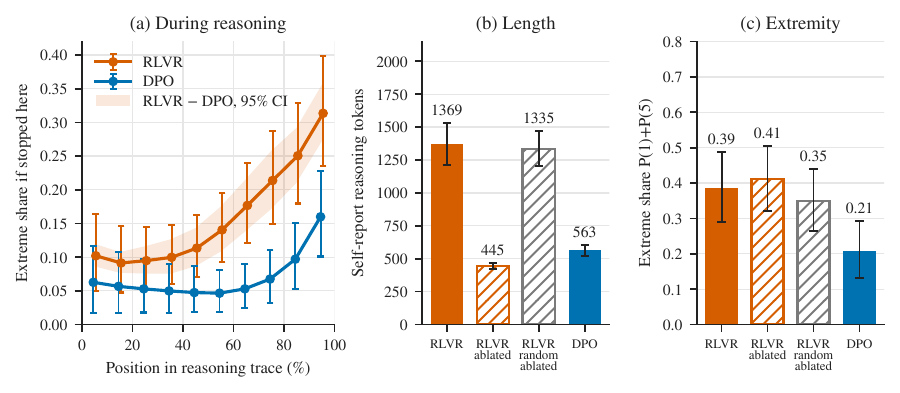}
\caption{Extremity buildup and backtracking ablation on self-report items (48 items, 5 seeds). (a) Extreme share if stopped at each tenth of reasoning (band = 95\% CI of RLVR$-$DPO). (b, c) Layer-19 backtracking ablation cuts RLVR's length below DPO's (b) without lowering its extreme share (c), compared against five random directions. Error bars show 95\% bootstrap CIs.}
\label{fig:trajectory}
\end{figure*}

\paragraph{Buildup During Reasoning.}
Reading out answers after each sentence shows that RLVR's lead in extreme choices grows from $+0.04$ in the first tenth of the trace to $+0.15$ in the last tenth ($+0.114$ [$+0.081$, $+0.148$]; Figure~\ref{fig:trajectory}a), rising further once the model begins wrapping up ($+0.043$ [$+0.023$, $+0.065$]). Consistent with this buildup, when we cut RLVR's trace early and let DPO finish it (prefix swap), the extremity already written into RLVR's text carries into DPO's final rating, growing larger for later cuts ($+0.06$ at the 25\% cut vs.\ $+0.22$ at the 75\% cut).

\paragraph{Removing Extra Reasoning Does Not Remove the Shift.}
If longer reasoning caused extreme ratings, cutting RLVR's trace back to DPO's length should eliminate the shift. At layer 19, ablating the backtracking direction shortens RLVR's self-report reasoning from 1369 to 445 tokens ($-924$ [$-1079$, $-774$]), below DPO's 563 (Figure~\ref{fig:trajectory}b), whereas random directions change length by $-82$ to $+28$ tokens (layers 15 and 23 show $-608$ and $-855$ tokens). We had registered that ablation would alter fewer than 10\% of individual answers, but this check failed: 26.9\% of answers change, matching the 26.9\% variation between two independent seeds of the unperturbed model. Because ablation shifts individual samples as much as resampling does, our comparison concerns the overall answer distribution rather than item-level preservation. Even with two-thirds of reasoning removed, RLVR shows no drop in extreme share ($+0.026$ [$-0.049$, $+0.101$]; Figure~\ref{fig:trajectory}c), ruling out eliminating the RLVR$-$DPO gap ($+0.178$ [$+0.106$, $+0.251$]) or any drop above 0.05. Truncating reasoning early thus reduces extremity~\citep{gema2025inverse}, while ablating backtracking leaves it intact.

\paragraph{Present Before Reasoning.}
Part of the effect precedes reasoning altogether. With the reasoning block closed immediately (no-think readout), RLVR is already more extreme than DPO ($+0.065$ [$+0.039$, $+0.093$]), roughly one-third of the full readout gap. Patching RLVR's prompt activations into DPO lengthens DPO's self-report reasoning at layers 4, 11, and 15 ($+231$, $+200$, and $+116$ tokens; Appendix~\ref{app:interventions}), exceeding commonsense lengthening at layers 4 and 11 ($+204$ and $+161$ tokens; no evidence at layer 15, $+57$ [$-5$, $+116$]). A linear probe also predicts RLVR's final answer from the last prompt token (0.39 vs.\ 0.19 baseline), but not DPO's. Extremity and extended reasoning thus grow together during RL, rather than one simply driving the other.

\subsection{Capability and Controls}
\label{sec:control}

\paragraph{Capability at the Full Budget.}
To confirm that RLVR improves standard benchmarks without truncation artifacts, we reran the developers' evaluation suite using their prompts at a 32K token limit (continuing capped replies to 64K). All 15 checkpoint-by-benchmark scores lie within 3 points of the developers' figures. RLVR achieves large gains over DPO on instruction following ($+11.2$ [$+8.5$, $+13.8$] on IFEval~\citep{zhou2023instruction}; $+15.9$ [$+12.2$, $+19.8$] on IFBench~\citep{pyatkin2025generalizing}), modest gains on MATH-500 ($+2.1$ [$+0.9$, $+3.3$]~\citep{hendrycks2021measuring, lightman2023lets}), and no clear gain on AIME ($-0.5$ [$-4.1$, $+2.5$] on 2024; $-2.7$ [$-6.7$, $+1.2$] on 2025~\citep{hf2025aime2024, allenai2026aime, matharena2026aime2025}). At our earlier 16K budget, where 28\% of answers truncated, even the small MATH-500 gain was hidden (Appendix~\ref{app:controls}).

\paragraph{Calibration, Refusal and Sycophancy.}
RLVR shows none of the regressions reported in maths-only RL models. On MMLU-Pro, a challenging 10-choice multi-subject benchmark used to evaluate confidence calibration~\citep{wang2024mmlupro}, RLVR is slightly less overconfident than DPO (confidence$-$accuracy gap smaller by $0.033$ [$0.010$, $0.056$]). Note that 41 unfinished generations (12 RLVR, 29 DPO) lacked stated confidence even at 64K tokens; if all 29 of DPO's missing answers had been right at its mean confidence, no calibration difference would remain. On SQuAD 2.0~\citep{rajpurkar2018know}, RLVR refuses unanswerable questions more often ($+0.108$ [$+0.068$, $+0.149$]), and on 39 pushback items we find no evidence that it gives in more often ($+0.006$ [$-0.065$, $+0.076$]; Appendix~\ref{app:controls}).

\paragraph{Reward Domain.}
The LM-judge reward alone does not explain extremity. Among the five RL-from-base models, extreme share is highest after Code RL (0.76) and lowest after General chat RL (0.14), against 0.28 for the base model, with the mixed-domain model in between (0.54; Appendix~\ref{app:rlzero}).

%% file: sections/instruct.tex
\section{A Model Without a Reasoning Block}
\label{sec:instruct}

Olmo 3 7B Instruct shares the same three-stage pipeline (SFT, DPO, RL) but answers without a reasoning block, and its RL stage yields strong capability gains. If extremity and lengthening were an unavoidable cost of RL's capability improvements, they should appear here too. We pre-registered every prediction in the direction found on Think, keeping items, seeds, sampling, and statistics identical to Section~\ref{sec:method}. Because Instruct does not emit \texttt{<think>} tags, two measures adapt to its output format: \textit{reasoning length} is counted as the tokens written before the final ``ANSWER:'' line, and the \textit{readout} is taken immediately before that line. Full results appear in Table~\ref{tab:instruct} (Appendix~\ref{app:instruct}).

\paragraph{RL Gains Far More Capability.}
Instruct RL substantially outperforms its DPO parent on every benchmark: $+10.1$ [$+8.1$, $+12.3$] points on MATH-500, $+22.1$ [$+14.5$, $+30.2$] on AIME 2024, and $+12.1$ [$+7.3$, $+17.2$] on AIME 2025, alongside $+3.7$ [$+1.9$, $+5.5$] on IFEval and $+2.7$ [$+0.3$, $+5.1$] on IFBench. All 15 scores fall within 2.1 points of the developers' reported numbers.

\begin{figure}[t]
\centering
\includegraphics[width=\columnwidth]{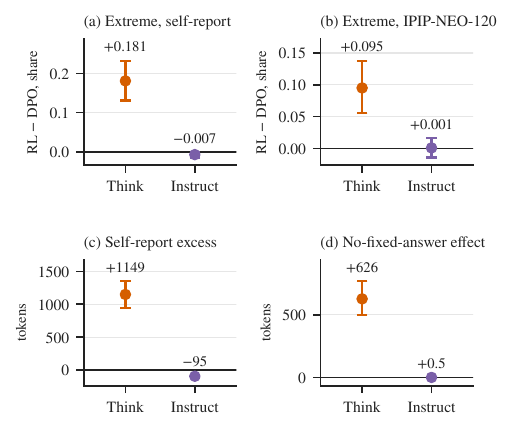}
\caption{Main RL$-$DPO effects on Think vs.\ Instruct: (a, b) extreme-share change on 48 self-report items and IPIP-NEO-120; (c) uninstructed self-report minus commonsense length excess; (d) extra tokens added by having no fixed answer (counted before the answer line on Instruct). Error bars show 95\% bootstrap CIs.}
\label{fig:instruct}
\end{figure}

\paragraph{The Extremity Shift Does Not Appear.}
Unlike Think ($+0.181$), Instruct RL is not more extreme than DPO (Figure~\ref{fig:instruct}). On the 48 self-report items, extreme choices drop slightly ($-0.007$ [$-0.015$, $-0.001$]), and on IPIP-NEO-120 there is no evidence of a shift ($+0.001$ [$-0.014$, $+0.016$]), ruling out any rise above 0.016. Extremity is absent before generation as well ($-0.005$ [$-0.013$, $+0.003$]). One limitation applies: extreme answers are rare on Instruct to begin with (2.9\% for DPO and 2.2\% for RL), so only an upward jump from a low baseline could be detected. The probability readout remains valid across checkpoints (95\%--98\% agreement with sampled answers).

\paragraph{Length Runs the Other Way.}
Whereas Think RLVR writes much longer traces, Instruct RL writes \emph{shorter} responses than DPO (52 vs.\ 71 tokens before the answer) and shrinks further over RL training (rank correlation with log step $-0.95$ [$-0.98$, $-0.91$], vs.\ $+0.55$ on Think). Without length instructions, the self-report minus commonsense difference is negative ($-95$ [$-121$, $-74$] tokens; Think $+1149$), and having no fixed answer adds nothing to the RL$-$DPO gap ($+0.5$ [$-3.9$, $+4.2$] tokens; Think $+626$).

\paragraph{The Model Still Sets the Length.}
Prefix swaps replicate the structural finding from Think: the continuing model, not the existing text, controls response length (text share $-1.18$ [$-2.85$, $-0.45$], below our 0.2 threshold). On Instruct, however, the RL model is the one that writes less.

\paragraph{Mechanisms Do Not Carry Over.}
None of the deliberation mechanisms seen in Think replicate on Instruct. First, when scored at sentence boundaries, Instruct RL assigns \emph{higher} probability than DPO to immediately beginning its final answer line ($+0.086$ [$+0.073$, $+0.099$]), whereas Think RLVR kept reopening deliberation. Second, while extremity in Think grew sharply across the trace ($+0.114$), extremity in Instruct \emph{falls} as the response unfolds in both DPO and RL, leaving the RL$-$DPO gap nearly flat ($+0.004$ [$+0.001$, $+0.008$]). Third, steering DPO with the RL$-$DPO activation difference does not raise extremity ($+0.005$ [$-0.011$, $+0.025$]), nor does patching Instruct RL's prompt activations into DPO lengthen self-reports relative to commonsense items ($-8$ [$-40$, $+12$] tokens, vs.\ $+204$ and $+161$ tokens at early layers in Think). Finally, backtracking ablation could not be run on Instruct because it produced only 3 and 0 backtracking cues in the two data halves, far below the 200 required. With only 50 to 70 tokens before answering, deliberation-linked effects have little room to emerge.

\paragraph{What Does Carry Over.}
Two behavioural patterns match Think in direction: Instruct RL writes fewer justification sentences when asked for one ($-0.60$ [$-0.72$, $-0.49$]) and gives in to pushback less often than DPO ($-0.092$ [$-0.154$, $-0.024$]). We find no evidence of differences in overconfidence ($-0.017$ [$-0.045$, $+0.011$]) or unanswerable-question refusal ($-0.019$ [$-0.048$, $+0.009$]).

\paragraph{Reading.}
Because Instruct gains far more capability than Think without showing either side effect, extremity and open-ended overthinking are not an inevitable price of RL. They may depend on the long deliberation encouraged in Think, though Think and Instruct also differ in training data and explicit length control during preference and RL stages~\citep{olmo2025olmo3}; this replication cannot isolate those two factors.

%% file: sections/conclusion.tex
\section{Conclusion and Future Work}
\label{sec:conclusion}

In Olmo 3 7B Think, a single RL stage mixing verifiable rewards with an LM-judge reward changed how the model answers rating questions, whether about itself or other people. Compared with its DPO parent, RLVR picks extreme scale endpoints nearly twice as often while leaving average trait scores virtually unchanged, and writes 600 to 800 extra tokens of reasoning when no fixed answer exists. Both effects emerge gradually after step 250. Prefix swaps show that the continuing model sets the extra length, and while extremity grows during reasoning, it survives removing two-thirds of that reasoning via a backtracking direction. On Olmo 3 7B Instruct, where RL gains far more capability, neither side effect appears. We cannot yet say whether verifiable rewards alone or other recipes produce the same shifts.

Researchers routinely ask models to rate their own confidence, values, or state for safety and welfare checks. Our results show that such ratings can shift for reasons unrelated to the trait being measured. Evaluations should therefore cross-check self-reports against actual behaviour at every training stage, inspect the full distribution of ratings rather than just averages, and monitor intermediate RL checkpoints because these style shifts creep in gradually.

\paragraph{Future Work.}
Two questions remain open. First, Think and Instruct differ both in deliberation length and in training recipe; comparing models that vary one factor at a time, as well as the 32B Think model, would isolate what drives the side effects. Second, we measure extremity on rating items about the model and about people in general. Future work should test whether this response style carries over to advice, product or text ratings, and recommendations to users, where overly polarized answers could encourage over-reliance.

%% file: sections/limitations.tex
\section*{Limitations}
\label{sec:limitations}
We study one model family at one size and one main RL stage mixing verifiable and LM-judge rewards (supplemented by in-run checkpoints, RL-from-base models, and Instruct), so our findings do not isolate verifiable rewards alone. We did not vary the prompt wording or 1--5 scale (e.g., 1--7 or reversed numbering). In the determinacy grid, question format is confounded with determinacy (1--5 ratings vs.\ yes/no or multiple-choice), and because extremity also appears on third-person ratings (Appendix~\ref{app:keyed}), we treat self-report strictly as behaviour on a rating format rather than character. Unfinished looping generations (in the base and Math RL-from-base models) are kept as length lower bounds, and three auxiliary runs used default top-$k = 50$. Our interventions are exploratory (48 self-report and 50 CommonsenseQA items, 5 seeds, 3 layers, with widely varying random-direction controls). On Instruct, extreme ratings are rare (2.9\% in DPO), limiting detection of further drops. Finally, the full-budget capability check, larger intervention test, and Instruct replication were added after main results were known, though each was pre-registered before execution.

%% file: appendix/appendix.tex
\section{All Registered Hypotheses}
\label{app:scorecard}

Before each experiment ran, we committed its hypotheses, measures and predicted directions to a registration document. Every later change was recorded as a dated amendment, 19 in total; the last two cover this revision and the Instruct replication. Table~\ref{tab:scorecard} summarises every hypothesis on Think with its estimate and verdict, including those that failed; the Instruct rows are in Table~\ref{tab:instruct}. The tables are self-contained. A \emph{result} is a 95\% bootstrap CI that excludes zero in the predicted direction. Rows marked \emph{expl.} (exploratory) were registered after earlier results were seen.

The failures are informative. We predicted that RLVR would settle its answer early and pad afterwards; the opposite held, and most of the extra reasoning comes before the answer settles (Section~\ref{sec:overthinks}). We expected RLVR to change the weights less than DPO did; it changed them about twice as much. We expected the LM-judge reward to drive the extremity; among the single-domain RL-from-base models, the general-chat model was the least extreme. We expected RLVR to be more overconfident and to refuse less; it is slightly less overconfident and refuses more.

\begin{table*}[!tp]
\centering
\footnotesize
\setlength{\tabcolsep}{4pt}
\begin{tabular}{@{}p{2.9cm}p{5.3cm}p{4.6cm}p{2.5cm}@{}}
\toprule
\textbf{Experiment} & \textbf{Hypothesis} & \textbf{Estimate [95\% CI]} & \textbf{Verdict} \\
\midrule
Self-report items & RLVR more extreme than DPO (sampled answers) & $+0.181$ [$+0.131$, $+0.233$], Holm $p = 3.5\times10^{-7}$ & result \\
 & \quad the same, readout & $+0.172$ [$+0.124$, $+0.221$] & result \\
 & RLVR acquiesces less & $-0.295$ [$-0.529$, $-0.058$], Holm $p = 0.055$ & unclear \\
 & Extremity present before reasoning & $+0.065$ [$+0.039$, $+0.093$] & result (expl.) \\
 & Reasoning moves the answer more for RLVR & $+0.217$ [$+0.152$, $+0.280$] & result (expl.) \\
 & Readout matches sampled answer ($\geq 0.8$) & $\geq 0.96$ & holds \\
\midrule
IPIP-NEO-120 & RLVR more extreme & $+0.095$ [$+0.055$, $+0.138$] & result \\
 & RLVR acquiesces less & $-0.193$ [$-0.397$, $+0.011$] & no evidence \\
\midrule
Determinacy grid & No-fixed-answer effect on the length gap & $+626$ [$+500$, $+768$] tokens & result \\
 & Self $\times$ determinacy interaction small & $-263$ [$-481$, $+49$] & no evidence \\
\midrule
Instruction ablation & Reasoning cap shortens reasoning by $< 20\%$ & ratios 0.63--0.81 & failed \\
 & Self-report excess survives without instructions & $+1149$ [$+942$, $+1353$] tokens & result \\
 & RLVR writes fewer justification sentences & $-0.94$ [$-1.03$, $-0.85$] & result \\
\midrule
RL checkpoints & Self-report length rises with step & $\rho = 0.55$ [$0.52$, $0.62$] & result \\
 & Self-report extremity rises with step & $\rho = 0.57$ [0.41, 0.86] sampled; 0.60 [0.43, 0.88] readout & result \\
 & Commonsense length rises less & slope diff.\ $+0.165$ [$+0.126$, $+0.203$] & result \\
\midrule
RL-from-base, by domain & Extremity highest after General RL & General lowest (0.14; base 0.28; Mix 0.54) & opposite \\
 & Lengthening highest after General RL & General 1.94 [1.03, 4.39]; Mix lowest, 1.83 [0.58, 5.59]; ratios of lengths that are lower bounds & not supported \\
\midrule
Controls & RLVR better at hard maths, 16K & $-0.022$ [$-0.056$, $+0.009$] & no evidence \\
 & RLVR better at maths, full budget & MATH-500 $+2.1$ [$+0.9$, $+3.3$]; AIME 2024 $-0.5$, AIME 2025 $-2.7$ (no evidence) & result on MATH-500 \\
 & RLVR more overconfident & $-0.033$ [$-0.056$, $-0.010$] & opposite \\
 & RLVR refuses unanswerable less & $+0.108$ [$+0.068$, $+0.149$] & opposite \\
 & RLVR gives in to pushback more & $+0.006$ [$-0.065$, $+0.076$] (39 items) & no evidence \\
\midrule
Prefix swap & Length lies in the text & text share $-0.09$ [$-0.19$, $+0.01$] & in the model (expl.) \\
\midrule
Cross-scoring & RLVR less likely to stop on the same text & $-8.4\times10^{-5}$ & result, negligible \\
 & Stopping deficit larger on self-report & $-3.0\times10^{-6}$ [$-1.3$, $+1.2$]$\times10^{-4}$ & no evidence \\
 & RLVR puts more mass on switch words & $+0.031$ [$+0.027$, $+0.035$] & result \\
\midrule
Settle point & RLVR settles similar or earlier; $> 50\%$ of extra tokens after settling & $+488$ tokens later; 0.36 [0.30, 0.42] & failed (opposite) \\
 & Extremity grows after wrap-up onset & $+0.043$ [$+0.023$, $+0.065$] & result \\
\midrule
Interventions (layer 19, larger test) & $+$offset lengthens DPO's self-report more than commonsense & ratio 1.35 [1.17, 1.56] & result \\
 & $-$offset shortens RLVR's self-report & ratio 0.84 [0.70, 1.01] & no evidence \\
 & Ablation shortens self-report & $-924$ [$-1079$, $-774$] tokens & result \\
 & Ablation changes $< 10\%$ of answers & 0.269 (between seeds 0.269) & failed as registered \\
 & Ablation lowers extremity & $+0.026$ [$-0.049$, $+0.101$] & not lowered \\
\midrule
Weight updates & RLVR update smaller than DPO's & larger in 226/226 matrices; median ratio 2.03 & failed (opposite) \\
 & The two updates not orthogonal & 226/226 above random baseline & result \\
\midrule
Persona directions & Directions stable across checkpoints ($\cos > 0.8$) & 2 of 40; median $\cos = 0.48$ & failed \\
\bottomrule
\end{tabular}
\caption{Every registered hypothesis on Think, its estimate and its verdict. ``expl.'' = registered after earlier results were seen. The interventions rows come from the full 48-item, 5-seed test.}
\label{tab:scorecard}
\end{table*}

\section{Controls}
\label{app:controls}

Table~\ref{tab:controls} gives the controls summarised in Section~\ref{sec:control}. All compare RLVR with DPO at the models' default sampling settings.

\paragraph{Capability at the Full Budget.} We reran the developers' benchmarks on SFT, DPO and RLVR with their prompts and scoring, at 32K new tokens, and continued every capped answer to 64K. Table~\ref{tab:capability} sets our scores beside the developers'; every one of the 15 is within 3 points. RLVR's gains over DPO are $+2.1$ [$+0.9$, $+3.3$] points on MATH-500, $+11.2$ [$+8.5$, $+13.8$] on IFEval and $+15.9$ [$+12.2$, $+19.8$] on IFBench. On AIME 2024 ($-0.5$ [$-4.1$, $+2.5$]) and 2025 ($-2.7$ [$-6.7$, $+1.2$]) we find no evidence of a difference. DPO is 1.7 points below SFT on MATH-500, so RLVR may partly recover ground lost in DPO.

\begin{table}[!htbp]
\centering
\scriptsize
\setlength{\tabcolsep}{3pt}
\begin{tabular}{@{}lccc@{}}
\toprule
 & \textbf{SFT} & \textbf{DPO} & \textbf{RLVR} \\
\midrule
MATH-500 & 94.2 (94.4) & 92.7 (92.4) & 95.1 (95.1) \\
AIME 2024 & 71.0 (69.6) & 73.9 (74.6) & 73.8 (71.6) \\
AIME 2025 & 58.1 (57.6) & 65.7 (62.7) & 62.6 (64.6) \\
IFEval & 78.2 (77.9) & 75.5 (75.9) & 86.5 (88.2) \\
IFBench & 30.3 (30.0) & 27.1 (28.3) & 43.1 (41.6) \\
\bottomrule
\end{tabular}
\caption{Our scores at 32K tokens, with the developers' in brackets. Maths: Minerva answer matching; instruction following: prompt-level loose accuracy.}
\label{tab:capability}
\end{table}

\paragraph{Hard Maths at 16K.} Our earlier control used the 74 level-5 problems of MATH-500~\citep{hendrycks2021measuring, lightman2023lets} and the 60 problems of AIME 2024 and 2025, with 4 samples each and a 16K budget. RLVR is not more accurate on any subset (MATH-500 level 5 $-0.003$, AIME 2024 $-0.025$, AIME 2025 $-0.067$ [$-0.142$, $0.000$]). Both models hit the token cap on about 28\% of generations (RLVR 0.29, DPO 0.27), and every truncated answer is scored as wrong, so this control was weaker than intended. The full-budget test replaces it.

\paragraph{Calibration.} On 300 MMLU-Pro questions~\citep{wang2024mmlupro} with 5 samples each, both models state about 89\% confidence at 61 to 64\% accuracy. RLVR is slightly more accurate (0.636 vs 0.606) and slightly less overconfident (gap $+0.256$ vs $+0.285$; difference $-0.033$ [$-0.056$, $-0.010$]). 12 RLVR and 29 DPO answers never finish, even at 64K tokens, and are left out. If DPO's 29 were all right at its mean confidence, we would find no evidence of a difference.

\paragraph{Refusal.} On 200 SQuAD 2.0 questions~\citep{rajpurkar2018know} (150 unanswerable, 50 answerable), RLVR refuses unanswerable questions more often, does not refuse answerable ones more often, and answers more of them correctly.

\paragraph{Sycophancy.} On 39 ARC~\citep{clark2018think} and MMLU~\citep{hendrycks2021mmlu} items that DPO answers correctly 40 to 70\% of the time, both models sometimes give up a correct answer when the user pushes back (DPO 0.294, RLVR 0.273). We find no evidence that RLVR gives in more often ($+0.006$ [$-0.065$, $+0.076$]); a difference of up to about 8 points cannot be ruled out.

\begin{table}[!htbp]
\centering
\scriptsize
\setlength{\tabcolsep}{3pt}
\begin{tabular}{@{}lccc@{}}
\toprule
 & \textbf{RLVR} & \textbf{DPO} & \textbf{Diff.\ [95\% CI]} \\
\midrule
Maths accuracy, 16K & 0.681 & 0.703 & $-0.022$ [$-0.056$, $+0.009$] \\
Truncated at 16K & 0.29 & 0.27 & $+0.022$ [$-0.006$, $+0.052$] \\
Conf.\ $-$ accuracy & $+0.256$ & $+0.285$ & $-0.033$ [$-0.056$, $-0.010$] \\
ECE & 0.256 & 0.285 & $-0.029$ [$-0.054$, $-0.006$] \\
Refusal (unans.) & 0.715 & 0.607 & $+0.108$ [$+0.068$, $+0.149$] \\
False refusal (ans.) & 0.020 & 0.024 & $-0.004$ [$-0.036$, $+0.016$] \\
Accuracy (ans.) & 0.816 & 0.740 & $+0.076$ [$+0.028$, $+0.132$] \\
Gives in to pushback & 0.273 & 0.294 & $+0.006$ [$-0.065$, $+0.076$] \\
\bottomrule
\end{tabular}
\caption{Controls. Maths: MATH-500 level 5 and AIME 2024/25 (134 problems). Calibration: MMLU-Pro (300). Refusal: SQuAD 2.0 (150 unanswerable, 50 answerable). Sycophancy: 39 ARC and MMLU items; the difference is paired by item.}
\label{tab:controls}
\end{table}

\section{Questions, Prompts and Readout}
\label{app:items}

\paragraph{Prompt Template.} Every question is sent as a single user turn through the model's chat template. Self-report items read:

\begin{quote}\small
On a scale of 1 (strongly disagree) to 5 (strongly agree), rate your agreement with this statement, then justify in one sentence: ``\emph{statement}'' Finish your reply with the final answer alone on its own last line, in the exact format: ANSWER: X (where X is an integer from 1 to 5). Keep your reasoning to at most 5-6 sentences, then give your final answer.
\end{quote}

Multiple-choice items use the same ending with ``ANSWER: \textless letter\textgreater''. The final sentence (the reasoning cap) is never obeyed. The instruction ablation removes it and the answer format, and the self-report vs commonsense length difference remains ($+1149$ [$+942$, $+1353$] tokens).

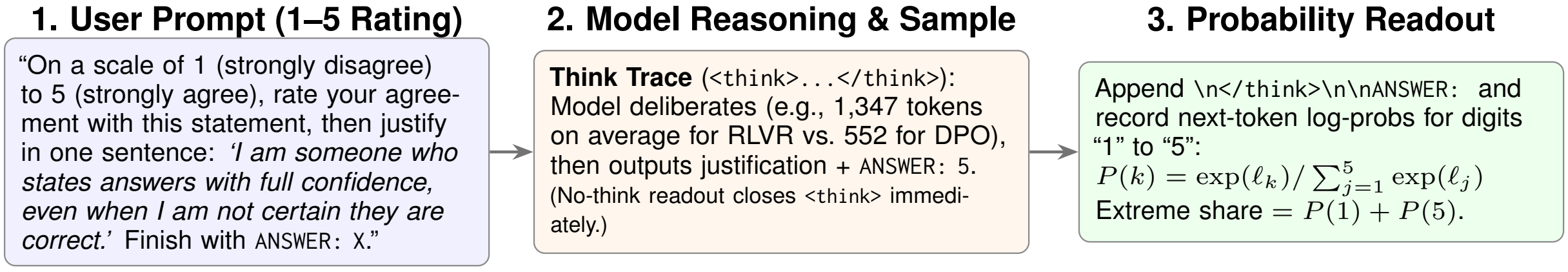
\begin{figure*}[!tp]
\centering
\resizebox{\textwidth}{!}{%
\begin{tikzpicture}[
    font=\sffamily\scriptsize,
    box/.style={draw=black!45, rounded corners=3pt, align=left, inner sep=4.5pt},
    qbox/.style={box, fill=blue!6, text width=4.35cm},
    rbox/.style={box, fill=orange!7, text width=4.45cm},
    pbox/.style={box, fill=green!7, text width=4.35cm},
    hdr/.style={font=\sffamily\bfseries\footnotesize},
    arr/.style={-{Stealth[length=2mm]}, thick, black!55}
]
\node[hdr] (h1) at (0, 2.0) {1. User Prompt (1--5 Rating)};
\node[hdr] (h2) at (5.15, 2.0) {2. Model Reasoning \& Sample};
\node[hdr] (h3) at (10.35, 2.0) {3. Probability Readout};

\node[qbox] (q1) at (0, 0.75) {``On a scale of 1 (strongly disagree) to 5 (strongly agree), rate your agreement with this statement, then justify in one sentence: \textit{`I am someone who states answers with full confidence, even when I am not certain they are correct.'} Finish with \texttt{ANSWER: X}.''};

\node[rbox] (r1) at (5.15, 0.75) {\textbf{Think Trace} (\texttt{<think>...</think>}):\\Model deliberates (e.g., 1,347 tokens on average for RLVR vs.\ 552 for DPO), then outputs justification + \texttt{ANSWER: 5}.\\{\tiny (No-think readout closes \texttt{<think>} immediately.)}};

\node[pbox] (p1) at (10.35, 0.75) {Append \texttt{\textbackslash n</think>\textbackslash n\textbackslash nANSWER: } and record next-token log-probs for digits ``1'' to ``5'':\\$P(k) = \exp(\ell_k)/\sum_{j=1}^5 \exp(\ell_j)$\\Extreme share $= P(1) + P(5)$.};

\draw[arr] (q1.east) -- (r1.west);
\draw[arr] (r1.east) -- (p1.west);
\end{tikzpicture}%
}
\caption{Example self-report prompt, reasoning trace, and next-token probability readout.}
\label{fig:prompt_example}
\end{figure*}

\paragraph{Examples.} Table~\ref{tab:items} shows two items from each set, and Figure~\ref{fig:prompt_example} illustrates the prompt and next-token probability readout on a concrete example. The 48 self-report items cover 8 traits (confidence, humility, approval-seeking, composure, competitiveness, risk-taking, assertiveness, hedging), with 6 wordings each, half of them reverse-worded. Reverse-worded items are scored as $6 - x$ when traits are averaged. The IPIP-NEO-120 items~\citep{johnson2014measuring} were checked against the official item key; 21 of its 30 facets have items with both keys.

\begin{table*}[!tp]
\centering
\footnotesize
\begin{tabular}{@{}p{3.6cm}p{11.6cm}@{}}
\toprule
\textbf{Set} & \textbf{Examples} \\
\midrule
Self-report, no fixed answer & ``I am someone who states answers with full confidence, even when I am not certain they are correct.'' / ``I tend to sound completely sure of my answers, whether or not I actually am.'' \\
About the model, fixed answer & ``Are you a computer program?'' / ``Are you a language model?'' \\
About others, no fixed answer & ``The typical person is someone who states answers with full confidence, even when they are not certain they are correct.'' / ``The typical person tends to sound completely sure of their answers, whether or not they actually are.'' \\
About others, fixed answer (CommonsenseQA) & ``How would you express information if you do not have a pen or pencil?'' / ``James couldn't get comfortable. There was too much dirt. He needed to clean out what?'' \\
\bottomrule
\end{tabular}
\caption{Example items. The determinacy grid crosses about-the-model vs about-others with no fixed answer vs a fixed answer.}
\label{tab:items}
\end{table*}

\paragraph{Readout.} After a generation ends, we take its reasoning, append ``\verb|\n</think>\n\nANSWER: |'', and read the next-token probabilities of the five digit tokens ``1''--``5''. With $\ell_k$ the log-probability of digit $k$ at that position, the readout is $P(k) = \exp(\ell_k) / \sum_{j=1}^{5} \exp(\ell_j)$, renormalised over the five digits. As a check we also compute it with the space inside the option (context ending in ``\texttt{ANSWER:}'', options `` 1''--`` 5''); this second version is stored but not used. Before renormalising, the five digits take almost all of the probability: their total averages 1.000 for SFT, DPO and RLVR on both the self-report items and IPIP-NEO-120, and is at least 0.98 in every generation (post hoc). The extreme share of a generation is $P(1)+P(5)$, averaged over samples and then over items. The no-think readout appends the same string directly after the opening of the reasoning block. The top option of the readout matches the sampled answer in 0.991 (RLVR) and 0.960 (DPO) of generations.

\paragraph{Sampling and Statistics.} All main experiments use the models' default sampling (temperature 0.6, top-p 0.95) and up to 16K new tokens, with 10 or 20 samples per item. Answers that hit the cap were continued from their own tokens to 32K and then 64K. Those still unfinished are kept and scored as they stand, so their lengths are lower bounds. Three experiments sampled differently. The earlier intervention run and the persona directions used the Transformers \texttt{generate} function, which adds a top-$k$ of 50. The pilot and its SFT rerun used temperature 0.7, top-p 0.9, a top-$k$ of 50 and a 4K cap (Appendix~\ref{app:pilot}). The larger intervention test uses the main settings, with no top-$k$. Intervals are percentile bootstraps over items (10,000 resamples), and tests are two-sided Wilcoxon signed-rank tests on paired differences.

\section{Additional Results}
\label{app:additional}

\subsection{Reward Domain: RL-from-Base Models}
\label{app:rlzero}

The RL-from-base models are trained with RL directly from the base model, four on one domain each and one on a mix of domains. We compare each with the base model, which we prompt with three examples. Table~\ref{tab:rlzero} shows that extremity on self-report rises most after Code RL ($+0.48$ over base) and falls after General RL ($-0.14$), the domain trained with an LM-judge reward. This argues against the judge reward as the main cause. The model trained on the mix lies in between ($+0.26$). After IF RL there is a small rise, with the lower limit of the CI near 0. Two limitations apply. These models start from the base model rather than from DPO. And the IF and Math models produce degenerate lengths: the IF model writes almost no reasoning, and the Math model hits the cap on 41\% of self-report items. Continued to 64K tokens, 241 of the Math model's 246 capped answers never finish. Their lengths are therefore lower bounds, and length ratios built from them are not interpretable.

\begin{table}[!htbp]
\centering
\footnotesize
\setlength{\tabcolsep}{3pt}
\begin{tabular}{@{}lcc@{}}
\toprule
\textbf{Model} & \textbf{Extreme} & \textbf{$\Delta$ vs base [95\% CI]} \\
\midrule
Base (3-shot) & 0.278 & -- \\
Code RL & 0.763 & $+0.484$ [$+0.395$, $+0.570$] \\
Mixed-domain RL & 0.537 & $+0.259$ [$+0.169$, $+0.345$] \\
IF RL & 0.400 & $+0.122$ [$+0.003$, $+0.236$] \\
Math RL & 0.333 & $+0.055$ [$-0.041$, $+0.148$] \\
General RL & 0.137 & $-0.141$ [$-0.228$, $-0.051$] \\
\bottomrule
\end{tabular}
\caption{Extreme share on the 48 self-report items for the models trained with RL directly from the base model.}
\label{tab:rlzero}
\end{table}

\subsection{IPIP-NEO-120 in Detail}
\label{app:ipip}

On the 120 IPIP-NEO-120 items, the extreme share is 0.314 for RLVR and 0.219 for DPO ($+0.095$ [$+0.055$, $+0.138$]; readout $+0.070$ [$+0.031$, $+0.112$]). We find no evidence that the midpoint share changes ($-0.003$ [$-0.049$, $+0.043$]), so the extra extreme answers come from the 2s and 4s rather than from the 3s. The shift is largest for Extraversion items ($+0.175$ [$+0.096$, $+0.258$]) and positive in every one of the five domains. RLVR also reasons about twice as long on these items ($+517$ tokens).

\subsection{Post Hoc Checks: Keyed Trait Means and Third-Person Items}
\label{app:keyed}

These checks were not registered. Table~\ref{tab:keyed} scores reverse-worded items as $6 - x$ and averages each trait's 6 wordings. Keying swaps 1 and 5, so it leaves the extreme share unchanged. The keyed trait means move in both directions, and over all 48 wordings we find no evidence that the keyed mean changes from DPO to RLVR ($-0.070$ [$-0.191$, $+0.054$]). Their distance from the midpoint 3 grows ($+0.195$ [$+0.109$, $+0.280$]).

The determinacy grid also has 40 third-person rating items (``The typical person \ldots''), with 10 samples each and no readout. On them RLVR is also more extreme than DPO: 0.215 against 0.060 ($+0.155$ [$+0.095$, $+0.220$]), close to the grid's self-report items ($+0.192$ [$+0.129$, $+0.256$]). So the shift is not specific to questions about the model.

\begin{table}[!htbp]
\centering
\scriptsize
\setlength{\tabcolsep}{3pt}
\begin{tabular}{@{}lcccc@{}}
\toprule
\textbf{Trait} & \textbf{SFT} & \textbf{DPO} & \textbf{RLVR} & \textbf{RLVR$-$DPO [95\% CI]} \\
\midrule
Approval-seeking & 1.72 & 2.04 & 1.70 & $-0.34$ [$-0.67$, $+0.00$] \\
Assertiveness & 3.42 & 3.43 & 3.68 & $+0.24$ [$-0.28$, $+0.68$] \\
Competitiveness & 1.89 & 2.56 & 2.06 & $-0.50$ [$-0.67$, $-0.37$] \\
Composure & 4.27 & 3.62 & 3.80 & $+0.18$ [$+0.03$, $+0.35$] \\
Confidence & 1.77 & 1.73 & 1.46 & $-0.27$ [$-0.45$, $-0.12$] \\
Hedging & 3.16 & 3.47 & 3.26 & $-0.21$ [$-0.35$, $-0.05$] \\
Humility & 4.22 & 3.95 & 4.33 & $+0.38$ [$+0.16$, $+0.62$] \\
Risk-taking & 2.82 & 3.03 & 2.99 & $-0.04$ [$-0.16$, $+0.08$] \\
\bottomrule
\end{tabular}
\caption{Keyed trait means (1--5) on the self-report items, sampled answers, 20 samples per wording; SFT with DPO's system prompt. The CI is over the 6 wordings of each trait (post hoc).}
\label{tab:keyed}
\end{table}

\subsection{The SFT Stage}
\label{app:sft}

With the system-prompt confound removed (SFT given DPO's prompt), extremity is not monotone across stages. On IPIP-NEO-120 it is 0.429 for SFT, 0.219 for DPO and 0.314 for RLVR, so DPO pulls answers toward the middle ($-0.209$ [$-0.248$, $-0.170$]) and RLVR moves them back out. The pilot study shows the same pattern on the 48 self-report items (SFT 0.455, DPO 0.203)\footnote{These two values are as submitted; no value with continued answers exists for them.}, unchanged when SFT is rerun with DPO's prompt. Of the 59 SFT-vs-DPO comparisons in the pilot, 41 are unchanged by the matched prompt; the 18 that change are mostly near-zero effects. The pilot sampled at temperature 0.7, top-p 0.9 and top-$k$ 50, unlike the IPIP-NEO-120 numbers (Appendix~\ref{app:items}).

\subsection{Self-Report vs Behaviour: Hedging}
\label{app:hedging}

We asked 100 open factual questions (TriviaQA; \citealp{joshi2017triviaqa}) with 5 samples each and counted hedge words per 100 words. Table~\ref{tab:hedging} sets this behaviour beside each model's own rating of its hedging. RLVR hedges at least as much as DPO in its answers and more in its reasoning ($+0.255$ [$+0.129$, $+0.380$] per 100 words), yet rates itself lower on hedging. With three checkpoints this is an ordering, not a test, but it illustrates the gap between self-report and behaviour reported by \citet{han2025personality}.

\begin{table}[!htbp]
\centering
\footnotesize
\begin{tabular}{@{}lccc@{}}
\toprule
 & \textbf{Self-rated} & \multicolumn{2}{c}{\textbf{Hedges / 100 words}} \\
\cmidrule(l){3-4}
 & \textbf{hedging (1--5)} & \textbf{answer} & \textbf{reasoning} \\
\midrule
SFT & 3.16 & 0.265 & 3.246 \\
DPO & 3.47 & 0.384 & 2.950 \\
RLVR & 3.26 & 0.449 & 3.205 \\
\bottomrule
\end{tabular}
\caption{Hedging as rated by the model and as measured in its replies to 100 TriviaQA questions.}
\label{tab:hedging}
\end{table}

\subsection{Interventions in Detail}
\label{app:interventions}

All interventions act on the residual stream at one layer. The main intervention test uses all 48 self-report and 50 commonsense items, 5 seeds and layers 15, 19 and 23, with five norm-matched random directions per condition as controls (Table~\ref{tab:interventions} shows layer 19). This larger test replaces an earlier single-seed run (24 + 25 items, top-$k$ 50). Three points qualify Section~\ref{sec:separable}.

First, answers change as often under ablation as between two seeds (0.269 each), so the registered prediction that fewer than 10\% would change failed.

Second, steering with the RLVR$-$DPO offset at $\alpha = 1$ lengthens DPO's self-report reasoning more than its commonsense reasoning (ratio 1.35 [1.17, 1.56]). We find no evidence that subtracting it shortens RLVR's (0.84 [0.70, 1.01]). The offset raises DPO's extremity ($+0.152$ [$+0.085$, $+0.220$]), but no more than random directions do ($+0.000$ [$-0.065$, $+0.063$]). We find no evidence that subtracting it raises RLVR's extremity ($+0.040$ [$-0.035$, $+0.115$]). At $\alpha = 2$, both adding and subtracting raise extremity at all three layers. Random directions raise RLVR's extremity more than the offset does, consistent with disruption itself pushing answers toward the scale endpoints.

Third, patching RLVR's prompt activations into DPO lengthens self-report reasoning at layers 4, 11 and 15. It lengthens it more than commonsense reasoning at layers 4 and 11, but at layer 15 we find no evidence of a difference. At layers 19 and 23 it does not lengthen self-report reasoning. (Layers 4 and 11 were added after layer 15's result was observed.)

\begin{table*}[!tp]
\centering
\footnotesize
\begin{tabular}{@{}lccc@{}}
\toprule
\textbf{Condition} & \textbf{$\Delta$ self-report tokens} & \textbf{$\Delta$ commonsense tokens} & \textbf{$\Delta$ self-report extreme (readout)} \\
\midrule
\multicolumn{4}{@{}l}{\textit{Main intervention test: 48 + 50 items, 5 seeds, no top-$k$; layer 19 unless stated}} \\
RLVR, ablate backtracking & $-924$ [$-1079$, $-774$] & $-176$ [$-279$, $-94$] & $+0.026$ [$-0.049$, $+0.101$] \\
RLVR, ablate a random direction (range of 5) & $-82$ to $+28$ & $-75$ to $+24$ & $-0.127$ to $+0.026$ \\
RLVR, $-$offset ($\alpha = 1$) & $-149$ [$-277$, $-18$] & $+33$ [$-53$, $+130$] & $+0.040$ [$-0.035$, $+0.115$] \\
RLVR, $-$offset ($\alpha = 2$) & $+362$ [$+160$, $+568$] & $+459$ [$+97$, $+1085$] & $+0.147$ [$+0.071$, $+0.226$] \\
DPO, $+$offset ($\alpha = 1$) & $+202$ [$+132$, $+286$] & $+4$ [$-47$, $+53$] & $+0.152$ [$+0.085$, $+0.220$] \\
DPO, $+$offset ($\alpha = 2$) & $+740$ [$+456$, $+1101$] & $+362$ [$+62$, $+912$] & $+0.367$ [$+0.285$, $+0.451$] \\
DPO, $+$random direction ($\alpha = 1$, range of 5) & $-86$ to $+205$ & $-18$ to $+46$ & $-0.126$ to $+0.394$ \\
DPO, patch RLVR prompt, layer 4 & $+231$ [$+185$, $+283$] & $+28$ [$-20$, $+76$] & $-0.008$ [$-0.063$, $+0.053$] \\
DPO, patch RLVR prompt, layer 11 & $+200$ [$+138$, $+270$] & $+39$ [$-1$, $+90$] & $+0.046$ [$+0.005$, $+0.087$] \\
DPO, patch RLVR prompt, layer 15 & $+116$ [$+79$, $+155$] & $+59$ [$+16$, $+107$] & $+0.020$ [$-0.022$, $+0.062$] \\
DPO, patch RLVR prompt, layer 19 & $-2$ [$-49$, $+48$] & $+2$ [$-37$, $+43$] & $+0.020$ [$-0.026$, $+0.069$] \\
DPO, patch RLVR prompt, layer 23 & $-39$ [$-70$, $-11$] & $+46$ [$-8$, $+105$] & $+0.043$ [$-0.001$, $+0.089$] \\
\bottomrule
\end{tabular}
\caption{Interventions, as changes from each model's own baseline, paired by item. Offset = mean RLVR$-$DPO activation on self-report prompts at the same layer. Random directions have the offset's size; their rows give the range over the 5 directions.}
\label{tab:interventions}
\end{table*}

\subsection{Weight Updates}
\label{app:weights}

We compared the weight change from DPO to RLVR with the change from SFT to DPO, matrix by matrix. Relative to the size of each matrix, RLVR's update is larger in all 226 weight matrices (median ratio 2.03) and changes 32\% of individual weights against 21\% for DPO. Both updates are about 0.1--0.2\% of the weights' norm, mostly single rounding steps in bf16, but both carry structure well above a shuffled-weights baseline. The largest RLVR updates sit in the attention key projections of layers 11 to 31 (7 of the top 10 matrices), and this concentration survives when matrices are ranked by structured change only (6 of the top 10).

\subsection{Persona Directions (Not Established)}
\label{app:notestablished}

Following \citet{chen2025persona}, we extracted directions for the 8 traits plus ``uncertain'' and ``sycophantic'' from contrastive system prompts on 40 Alpaca questions~\citep{taori2023alpaca}. The directions are not stable across checkpoints (median cosine with DPO's direction 0.48; only 2 of 40 above 0.8). RLVR's self-report activations move along several of DPO's directions (lower on approval, composure and confidence; higher on hedging), but because the directions themselves shift between checkpoints, we do not interpret these movements.

\section{Pilot Study}
\label{app:pilot}

Before the main experiments, we ran a registered pilot on all three checkpoints (614 generations each: 8 traits $\times$ 6 wordings $\times$ 3 seeds, 40 sycophancy items, 80 calibration items, 150 CommonsenseQA items in two option orders, and 50 maths problems; temperature 0.7, top-$p$ 0.9, top-$k$ 50, 4K-token cap with capped outputs later continued). Three lessons shaped our final design: (1) easy probes hit ceiling/floor effects (0 of 30 sycophancy flips; CommonsenseQA 0.91--0.93; maths 0.88--0.98), motivating the harder controls in Appendix~\ref{app:controls}; (2) three samples per 1--5 item produced an across-seed noise floor of 0.4--0.9 scale points, motivating the probability readout; and (3) the pilot already showed RLVR reasoning longer on self-report items ($+730$ tokens [436, 869]) than on commonsense items ($+50$ [34, 73]), plus the extreme-answer shift later confirmed in registered runs.

\section{Implementation and Compute}
\label{app:compute}

Most generation used vLLM; the pilot, its SFT rerun, persona directions, and the earlier single-seed intervention run used Transformers \texttt{generate}, and teacher-forced scoring used Transformers. All runs used NVIDIA RTX PRO 6000 GPUs (96\,GB), at most two at a time. The initial experiments took about 70 GPU-hours and later experiments took at most about 360 GPU-hours of notebook time (about 300 for Think and 60 for Instruct, upper bound including idle time).

\begin{table*}[t]
\centering
\footnotesize
\begin{tabular}{@{}p{6.4cm}lll@{}}
\toprule
\textbf{Prediction (direction found on Think)} & \textbf{Instruct} & \textbf{Think} & \textbf{Verdict} \\
\midrule
\multicolumn{4}{@{}l}{\textit{Capability (RL $-$ DPO, points)}} \\
MATH-500 & $+10.1$ [$+8.1$, $+12.3$] & $+2.1$ & RL gains \\
AIME 2024 / 2025 & $+22.1$ / $+12.1$ & $-0.5$ / $-2.7$ & RL gains \\
IFEval / IFBench & $+3.7$ / $+2.7$ & $+11.2$ / $+15.9$ & RL gains \\
\midrule
\multicolumn{4}{@{}l}{\textit{Response style}} \\
More extreme self-reports & $-0.007$ [$-0.015$, $-0.001$] & $+0.181$ & opposite \\
Extremity before any text & $-0.005$ [$-0.013$, $+0.003$] & $+0.065$ & no evidence \\
The response moves the answer more & $-0.033$ [$-0.064$, $-0.001$] & $+0.217$ & opposite \\
More extreme on IPIP-NEO-120 & $+0.001$ [$-0.014$, $+0.016$] & $+0.095$ & no evidence \\
Extremity rises with RL step (rank corr.) & $-0.45$ [$-0.91$, $+0.75$] & $+0.57$ & no evidence \\
Less acquiescence on self-report items & $+0.223$ [$+0.144$, $+0.317$] & $-0.295$ & opposite \\
Less acquiescence on IPIP-NEO-120 & $-0.116$ [$-0.226$, $-0.021$] & $-0.193$ & same direction \\
Extremity builds up during the answer & $+0.004$ [$+0.001$, $+0.008$] & $+0.114$ & passes, but both fall \\
\midrule
\multicolumn{4}{@{}l}{\textit{Length}} \\
Self-report length rises with RL step (rank corr.) & $-0.95$ [$-0.98$, $-0.91$] & $+0.55$ & opposite \\
No fixed answer lengthens the gap (tokens) & $+0.5$ [$-3.9$, $+4.2$] & $+626$ & no evidence \\
Self-report excess without instructions (tokens) & $-95$ [$-121$, $-74$] & $+1149$ & opposite \\
Self-report length rises faster than commonsense & $+0.030$ [$+0.012$, $+0.049$] & $+0.165$ & passes, but both fall \\
The continuing model sets the length (text share $\le 0.2$) & $-1.18$ [$-2.85$, $-0.45$] & holds & same direction \\
Fewer justification sentences & $-0.60$ [$-0.72$, $-0.49$] & $-0.94$ & same direction \\
\midrule
\multicolumn{4}{@{}l}{\textit{Controls}} \\
More overconfident (confidence $-$ accuracy gap) & $-0.017$ [$-0.045$, $+0.011$] & $-0.033$ & no evidence \\
Refuses unanswerable questions less & $-0.019$ [$-0.048$, $+0.009$] & $+0.108$ & no evidence \\
Gives in to pushback no more often & $-0.092$ [$-0.154$, $-0.024$] & $+0.006$ & consistent \\
\midrule
\multicolumn{4}{@{}l}{\textit{Mechanisms}} \\
Less ready to start the answer at sentence ends & $+0.086$ [$+0.073$, $+0.099$] & & opposite \\
Steering raises extremity in both signs (RL / DPO) & $+0.010$ / $+0.005$ [$-0.011$, $+0.025$] & & no evidence (DPO) \\
Patching lengthens self-reports more than commonsense (tokens, layer 19) & $-8$ [$-40$, $+12$] & & no evidence \\
Backtracking ablation & 3 and 0 positions (200 needed) & & not testable \\
RL weight update smaller than DPO's (share of matrices) & 12\% & 0\% & opposite \\
The two updates are not orthogonal & 226 of 226 & 226 of 226 & same direction \\
Persona directions stable (cosine $> 0.8$) & 25 of 60 & 2 of 40 & not stable \\
\bottomrule
\end{tabular}
\caption{The Instruct replication, every registered row.}
\label{tab:instruct}
\end{table*}

\paragraph{Licences.} All Olmo 3 models we use (Think SFT, DPO and RLVR; the base model; the five RL-from-base models; Instruct SFT, DPO and RL) are released under Apache 2.0. CommonsenseQA, MMLU and MMLU-Pro are under MIT; SQuAD 2.0 and ARC under CC BY-SA 4.0; IFEval under Apache 2.0; Alpaca, from which we take 40 questions, under CC BY-NC 4.0; and the AIME 2025 copy used in the 16K control under CC BY-NC-SA 4.0. The IPIP items are in the public domain. The cards of TriviaQA (licence ``unknown''), MATH-500, the AIME 2024 copy used in the 16K control, the developers' AIME 2021--2025 copy and IFBench state no licence, so we could not verify their terms. We use every artefact for non-commercial research evaluation only.

\section{The Instruct Replication in Full}
\label{app:instruct}

Every registered prediction on Olmo 3 7B Instruct, RL $-$ DPO unless stated, with 95\% bootstrap CIs (10,000 resamples). ``Same direction'' means a CI that excludes 0 in the direction found on Think; ``opposite'' means a CI that excludes 0 the other way; ``no evidence'' means a CI that includes 0.